\documentclass[10pt,twocolumn]{article}
\usepackage[margin=0.75in,columnsep=0.25in]{geometry}
\usepackage{amsmath,amssymb,bm}
\usepackage{booktabs}
\usepackage{graphicx}
\usepackage[table]{xcolor}
\usepackage{subcaption}
\usepackage{algorithm}
\usepackage{algpseudocode}
\usepackage[numbers,sort&compress]{natbib}
\usepackage{placeins}   
\usepackage{hyperref}
\usepackage{stfloats}   
\usepackage[T1]{fontenc}

\newcommand{\best}[1]{\cellcolor{gray!25}\textbf{#1}}

\newcommand{\R}{\mathbb{R}}
\newcommand{\E}{\mathbb{E}}
\newcommand{\KL}{D_{\mathrm{KL}}}
\newcommand{\N}{\mathcal{N}}
\newcommand{\diag}{\operatorname{diag}}

\title{Offline Abstract World Model for\\Autonomous Racing from LiDAR}

\author{
Aimen Boukhari\\
\small École Nationale Supérieure d'Informatique (ESI), Algiers, Algeria\\
\small 
\href{mailto:mn_boukhari@esi.dz}{mn\_boukhari@esi.dz}
}

\date{}

\begin{document}
\maketitle

\begin{abstract}
\bfseries
Autonomous racing remains challenging due to the difficulty of generalizing
learned driving policies to unseen tracks. Conventional approaches often rely
on explicit state estimation, which can introduce computational overhead and
sensitivity to estimation errors. Although deep reinforcement learning (RL)
has shown promising results in autonomous racing, particularly in F1TENTH,
online training requires extensive environment interactions and can lead to
collisions and vehicle damage. Offline learning offers an alternative by
reducing the need for online experimentation. Recent advances in world models
have demonstrated their potential for model-based planning and control in
robotics. Inspired by recent developments in offline world modeling, this work
investigates the application of Online Planning with Offline Skill Models
(OPOSM)~\cite{freed2023learning} to autonomous racing. The OPOSM
framework is adapted to F1TENTH by modifying its planning procedure and relying
exclusively on LiDAR observations, without requiring explicit state estimates.
During inference, the learned world model is used to evaluate candidate skill
sequences, while the Cross-Entropy Method (CEM) iteratively optimizes them to
maximize the predicted driving reward, enabling planning without further
online training. Experimental results show that the proposed approach achieves
an 82\% lap-completion rate on unseen tracks, compared with 67\% for the offline
baseline IQL and 42\% for the online baseline PPO-LSTM. The implementation is publicly available at
\href{https://github.com/aymen-000/Dream2Drive}{Code}.
\end{abstract}

\section{Introduction}
\label{sec:intro}

Autonomous racing is a demanding testbed for perception, planning, and control: the vehicle operates near its handling limits at high speed, decisions must be made in real time, and a single mistake typically ends in a collision. A further difficulty is generalization. A driving policy is usually developed on a few circuits but must perform on layouts it has never seen (e.g., trained on Austin, raced elsewhere). The 1/10-scale F1TENTH platform~\cite{okelly2020f1tenth} has become a standard benchmark for this problem~\cite{evans2024unifying}.

Classical approaches decompose racing into a sense--plan--act pipeline~\cite{evans2024unifying}. A map of the track is built offline (e.g., with SLAM~\cite{cadena2016past}) and the vehicle is localized within it online; a global raceline is computed by trajectory optimization~\cite{heilmeier2020minimum}; and a controller tracks the resulting trajectory, for example Pure Pursuit~\cite{coulter1992implementation,becker2023model} or model predictive control (MPC)~\cite{liniger2015optimization,kabzan2019learning}. These pipelines can be fast and precise, but they depend on accurate state estimation and a map, which adds computation and makes performance sensitive to estimation errors and to changes between tracks.

Learning-based methods replace part or all of this pipeline with a neural network that maps raw sensor data (commonly one or more downsampled 2D LiDAR scans, sometimes with the vehicle speed) directly to control commands~\cite{evans2024unifying}. Imitation learning (IL) trains such a network to reproduce an expert or a classical controller~\cite{pomerleau1988alvinn,bojarski2016end,zarrar2024tinylidarnet}. It requires an expert and suffers from distribution shift, since small errors drive the agent into states absent from the demonstrations~\cite{ross2011reduction}. Deep reinforcement learning (RL) instead optimizes a task reward through trial and error, with algorithms such as DQN, TD3, and PPO~\cite{mnih2015human,fujimoto2018addressing,schulman2017proximal}, and has produced strong racing agents, including champion-level play in Gran Turismo~\cite{wurman2022outracing} and F1TENTH policies using LiDAR only~\cite{hell2024lidar}. However, online RL needs a very large number of environment interactions, and exploration implies crashes that are costly or unsafe on physical hardware.

World models offer a more sample-efficient route. A world model learns how observations evolve under actions, so that an agent can reason about consequences in imagination rather than in the real environment~\cite{ha2018world,hafner2019learning}. The Dreamer family learns behaviors inside the model~\cite{hafner2020dream,hafner2021mastering}, and Dreamer agents have been applied to F1TENTH racing, where they transfer zero-shot to unseen tracks~\cite{brunnbauer2022latent,shrestha2023sense}. A second line of work trains latent world models on pre-collected, reward-free trajectories and uses them for test-time planning, e.g., DINO-WM~\cite{zhou2024dinowm}, PLDM~\cite{sobal2025plds}, and LeWM~\cite{maes2026lewm}, which are evaluated on manipulation and navigation tasks such as Push-T.

Most racing agents above are nonetheless trained online, which is undesirable for safety-critical driving. Offline learning from a fixed dataset avoids this~\cite{levine2020offline}, and the dataset can be generated cheaply by a classical controller~\cite{koirala2024f1tenth}. A complementary idea is \emph{temporal abstraction}: instead of choosing primitive actions at every step, the agent chooses among temporally extended behaviors, or \emph{skills}~\cite{sutton1999between}, and thus decides at a coarser time scale. Skills can be extracted from offline data~\cite{ajay2021opal,pertsch2021accelerating,zhou2021plas}, but these methods learn a task-specific high-level policy by model-free RL, so each new objective requires retraining. Freed et al.~\cite{freed2023learning} proposed Online Planning with Offline Skill Models (OPOSM), which learns skills together with a skill-conditioned temporally abstract world model from reward-free offline data and plans with an arbitrary reward only at inference time. OPOSM is chosen because it (i)~trains entirely offline without a reward, (ii)~avoids the compounding error of one-step models by predicting the outcome of a whole skill, and (iii)~lets the objective be specified at test time. Whether this reward-free formulation yields good generalization to unseen racetracks is an empirical question, which is studied here.

In this paper, OPOSM is adapted to map-free racing from raw LiDAR in the F1TENTH simulator. The model is trained offline on trajectories from three tracks, and at test time planning over skills is performed with the cross-entropy method (CEM)~\cite{rubinstein1999cross,deboer2005tutorial} using a reward computed from predicted LiDAR scans only. On $19$ held-out tracks, the approach completes $82.5\%$ of laps, compared with $66.7\%$ for an offline baseline (IQL) and $42.1\%$ for an online baseline (PPO-LSTM). The contributions are:
\begin{itemize}
  \item OPOSM~\cite{freed2023learning} is adapted to LiDAR-only, map-free racing in F1TENTH, with a modified planning procedure: CEM over skills and a map-free LiDAR clearance reward.
  \item Zero-shot generalization to $19$ unseen tracks is evaluated, and success rate, collision rate, and lap time are compared against two baselines: an online RL agent (PPO-LSTM) and an offline RL agent (IQL).
  \item The model's imagined LiDAR scans are analyzed qualitatively, by comparing predicted and observed scans at the boundaries of executed skills.
  \item The inference-time planning parameters (plan length, population size, number of CEM iterations, and replanning interval) are ablated.
\end{itemize}

\section{Related Work}
\label{sec:related}

\paragraph{Classical autonomous racing.}
Classical racing stacks split the problem into estimation, planning, and tracking~\cite{evans2024unifying}. Mapping and localization rely on SLAM and filtering~\cite{cadena2016past}; global planning computes a time- or curvature-optimal raceline from the map~\cite{heilmeier2020minimum}; and tracking uses geometric controllers such as Pure Pursuit and its model- and acceleration-aware extensions~\cite{coulter1992implementation,becker2023model} or optimization-based control such as MPC~\cite{liniger2015optimization} and learning-based MPC~\cite{kabzan2019learning}. These methods are strong when the map and state estimate are accurate, but they need both. In contrast, the proposed planner uses only the current LiDAR scan.

\paragraph{Learning-based racing from LiDAR.}
End-to-end agents map LiDAR scans to commands. Imitation-based models such as TinyLidarNet use a lightweight 1D CNN on 2D LiDAR and generalize to unseen tracks~\cite{zarrar2024tinylidarnet}; the general IL setting suffers from distribution shift~\cite{ross2011reduction}. Model-free RL agents using LiDAR-only observations transfer to unseen tracks~\cite{hell2024lidar}, and carefully designed RL policies have outperformed MPC and human drivers on a physical F1TENTH car~\cite{czechmanowski2025learning}. These agents are trained online with a task reward. Koirala and Fleming~\cite{koirala2024f1tenth} instead study offline RL in F1TENTH, training policies from data collected by a waypoint-based controller and evaluating zero-shot transfer; their policies are trained for a reward, whereas the proposed approach is reward-free and plans at test time.

\paragraph{World models for control and racing.}
World models learn latent dynamics for planning or for learning behaviors in imagination~\cite{ha2018world,hafner2019learning,hafner2020dream,hafner2021mastering}, including on physical robots~\cite{wu2022daydreamer} and with planning-based latent models~\cite{hansen2024tdmpc2}. In racing, Dreamer agents with LiDAR observations transfer zero-shot to unseen F1TENTH tracks~\cite{brunnbauer2022latent}; multimodal LiDAR and camera perception improves robustness in head-to-head racing~\cite{shrestha2023sense}; and LiDAR Dreamer introduces an architecture specialized for LiDAR~\cite{lidardreamer2025}. These approaches learn their world model online from task-specific experience. Reward-free latent world models trained on offline data and used for test-time planning, such as DINO-WM~\cite{zhou2024dinowm}, PLDM~\cite{sobal2025plds}, LeWM~\cite{maes2026lewm}, and V-JEPA~2~\cite{assran2025vjepa2}, are evaluated on manipulation and navigation rather than high-speed racing. Planning in such models is typically sampling-based, e.g., CEM or MPPI~\cite{williams2017mppi}.

\paragraph{Offline RL and skill discovery.}
Offline RL learns from a fixed dataset~\cite{levine2020offline}, either with model-free methods that stay close to the data~\cite{fujimoto2019off,kumar2020conservative} or model-based methods that rely on pessimism~\cite{kidambi2020morel,yu2020mopo}. Temporal abstraction through skills or options~\cite{sutton1999between} reduces the effective horizon. OPAL, SPiRL, and PLAS extract skills from offline data and learn a task-specific high-level policy~\cite{ajay2021opal,pertsch2021accelerating,zhou2021plas}; SkiMo learns a skill-level dynamics model but with online interaction~\cite{shi2022skimo}; and DADS discovers skills without a reward but with online experience~\cite{sharma2020dads}. OPOSM~\cite{freed2023learning} learns skills and a skill-conditioned temporally abstract world model entirely offline, without rewards, and plans with an arbitrary reward at inference.

\paragraph{Positioning.}
To the best of our knowledge, no prior work applies a reward-free, offline, temporally abstract world model to map-free LiDAR racing and compares it with both online and offline RL baselines on held-out tracks. The setting considered here differs from Dreamer-based racing agents (online training), from offline RL for F1TENTH (reward-dependent policies), and from IL (behavior cloning without test-time planning).

\section{Methodology}
\label{sec:method}

This work studies whether a world model learned \emph{purely from pre-collected trajectories} can be used at test time to select collision-free behavior for autonomous racing from raw LiDAR alone. The pipeline has three stages: (i)~an offline dataset of driving trajectories is collected in the F1TENTH simulator (Sec.~\ref{sec:data}); (ii)~a skill-conditioned, temporally abstract world model is trained on this dataset without any online interaction (Sec.~\ref{sec:model}, Fig.~\ref{fig:train_arch}); and (iii)~at inference time, the learned model is used for sampling-based planning with the cross-entropy method (CEM) (Sec.~\ref{sec:planning}).

\subsection{Problem Formulation}
\label{sec:problem}

Autonomous racing is formulated as a partially observable Markov decision process (POMDP) $(\mathcal{S}, \mathcal{O}, \mathcal{A}, \mathcal{P}, \Omega, r, \gamma)$, where $\Omega(o \mid s)$ is the observation function and $\gamma \in [0,1)$ is the discount factor.

\paragraph{State space $\mathcal{S}$.}
The underlying vehicle state is
$s_t = [x_t, y_t, \delta_t, v_t, \psi_t, \dot{\psi}_t, \beta_t]^\top \in \R^7$,
comprising the global position $(x_t, y_t)$, steering angle $\delta_t$, longitudinal velocity $v_t$, yaw angle $\psi_t$, yaw rate $\dot{\psi}_t$, and side-slip angle $\beta_t$. The state is logged during data collection and evaluation but is never observed by the agent. In particular, the global pose $(x_t, y_t, \psi_t)$ is excluded from all network inputs, so that the learned model is map-agnostic and can transfer across tracks.

\paragraph{Observations $\mathcal{O}$.}
The agent receives egocentric range observations $o_t \in [0, R_{\max}]^{D_{\text{lidar}}}$ from a 2D LiDAR scanner with a forward field of view of $\pi$~rad, uniformly subsampled to $D_{\text{lidar}} = 20$ beams and clipped to $R_{\max} = 10.0$~m. $\Omega$ is the ray-casting of the track boundary from the vehicle pose.

\paragraph{Actions $\mathcal{A}$.}
Primitive actions $a_t = [\delta_{\text{cmd}}, v_{\text{cmd}}]^\top \in \R^2$ comprise the desired steering angle $\delta_{\text{cmd}} \in [-\delta_{\max}, \delta_{\max}]$ with $\delta_{\max} = 0.4$~rad and the target speed $v_{\text{cmd}} \in [0, v_{\max}]$ with $v_{\max} = 8.0$~m/s.

\paragraph{Dynamics $\mathcal{P}$.}
The F1TENTH simulator~\cite{okelly2020f1tenth} integrates a single-track dynamic vehicle model~\cite{rajamani2011vehicle,althoff2017commonroad} with front and rear cornering stiffnesses $(C_{S_f}, C_{S_r})$, friction coefficient $\mu = 1.0489$, mass $m = 3.74$~kg, and yaw moment of inertia $I_z = 0.04712$~kg\,m$^2$. The agent has no access to the resulting transition kernel $\mathcal{P}(s_{t+1} \mid s_t, a_t)$, and it is never queried during training.

\paragraph{Reward.}
No reward is used for learning. The model is trained reward-free, and a task reward is specified only at inference time (Sec.~\ref{sec:cem}), which allows the same model to be reused for different objectives without retraining.

\paragraph{Goal.}
Given only a fixed offline dataset $\mathcal{D}_{\text{offline}}$, learn a model that, at test time and from egocentric LiDAR alone, supports selecting actions that keep the vehicle collision-free, including on tracks unseen during training.

\subsection{Offline Skill Learning and Temporally Abstract World Models}
\label{sec:background}

\paragraph{Why offline learning.}
In offline reinforcement learning, the agent learns from a fixed dataset without further environment interaction~\cite{levine2020offline}. This setting suits autonomous racing, where trial-and-error exploration implies crashes that are costly or unsafe on physical hardware. Offline methods fall into two broad families. \emph{Model-free} methods constrain the learned policy or value function to the support of the data, e.g., through policy constraints~\cite{fujimoto2019off} or conservative value estimates~\cite{kumar2020conservative}. \emph{Model-based} methods learn a one-step dynamics model and plan or optimize a policy with it, relying on pessimism to avoid exploiting model errors~\cite{kidambi2020morel,yu2020mopo}. Step-by-step models, however, suffer from compounding prediction errors over long horizons~\cite{ha2018world,hafner2020dream}, a significant limitation for planning.

\paragraph{Offline skill discovery.}
Temporal abstraction replaces primitive actions with temporally extended behaviors (\emph{skills} or options~\cite{sutton1999between}), allowing decisions at a coarser time scale. OPAL~\cite{ajay2021opal}, PLAS~\cite{zhou2021plas}, and SPiRL~\cite{pertsch2021accelerating} extract skills from offline data by treating a skill as a latent variable $z$ and maximizing an evidence lower bound (ELBO) on the likelihood of the demonstrated actions. The result is a skill-conditioned low-level policy $\pi_\theta(a \mid s, z)$ and a skill prior. All three then learn a task-specific high-level policy over skills with model-free RL, so a new objective requires retraining; PLAS additionally uses single-step latent actions and thus performs no temporal abstraction.

\paragraph{Temporally abstract world models (TAWM).}
Freed et al.~\cite{freed2023learning} proposed \emph{Online Planning with Offline Skill Models} (OPOSM), which jointly learns skills and a skill-conditioned \emph{temporally abstract} world model $p_\xi(s_T \mid s_0, z)$ from offline data. The TAWM predicts the state reached after executing skill $z$ for a fixed horizon of $T$ steps directly from the initial state, without predicting intermediate states or actions. It therefore avoids the compounding error of one-step models and, being reward-free, admits any reward function at planning time. Using a skill-conditioned policy $\pi_\theta$, a skill prior $p_\omega(z \mid s_0)$, a skill posterior $q_\phi(z \mid \tau_{0:T})$, and the TAWM, OPOSM maximizes
\begin{equation}
\begin{split}
\mathcal{L} = \E_{\tau_{0:T}\sim\mathcal{D}}\Big[&\E_{q_\phi}\big[\log \pi_\theta(\vec a \mid \vec s, z) + \log p_\xi(s_T \mid s_0, z)\big]\\
&- \KL\big(q_\phi(z\mid\tau_{0:T}) \,\|\, p_\omega(z\mid s_0)\big)\Big],
\end{split}
\label{eq:elbo}
\end{equation}
where $\tau_{0:T}$ is a length-$T$ sub-trajectory sampled uniformly from the dataset. The first two terms are the log-likelihoods of the demonstrated actions and of the long-horizon transition, and the KL term compresses the skill space. Freed et al.\ observe that jointly maximizing~\eqref{eq:elbo} can let the posterior encode uncontrolled environmental stochasticity into $z$, causing the model to overestimate how strongly skills influence outcomes. To prevent this, the posterior is trained to match the true causal posterior $p(z \mid \vec s, \vec a) \propto \pi_\theta(\vec a \mid \vec s, z)\, p_\omega(z \mid s_0)$ with an EM-style procedure (Sec.~\ref{sec:training}).

\paragraph{Why OPOSM.}
It is hypothesized that a useful world model should (1)~be trainable on offline, pre-collected trajectories and (2)~support test-time behavior optimization, i.e., planning against an arbitrary objective supplied at inference time. This principle underlies recent latent world models such as DINO-WM~\cite{zhou2024dinowm}, trained on offline trajectories and used for test-time planning, and V-JEPA~2~\cite{assran2025vjepa2}, which plans in the latent space of a video model. OPOSM satisfies both requirements compactly: it is trained entirely offline, it plans over a short sequence of skills rather than a long sequence of primitive actions, and its closed-loop low-level policy provides feedback during execution. How this approach generalizes to collision-free racing on F1TENTH tracks using only LiDAR is studied.

\subsection{Offline Dataset}
\label{sec:data}

The offline dataset $\mathcal{D}_{\text{offline}} = \{\tau^{(i)}\}_{i=1}^{N}$ consists of $N$ trajectories collected on three racetracks with different geometries (Spielberg, Austin, and Moscow Raceway) in the F1TENTH simulator~\cite{okelly2020f1tenth}. Each trajectory stores LiDAR observations and executed actions, $\tau = (o_0, a_0, o_1, a_1, \dots)$; no rewards or global poses are used for learning.

Trajectories are generated by an automated Pure Pursuit controller~\cite{coulter1992implementation} tracking the track centerline at target speeds $v_{\text{target}} \in \{4.0, 5.0, 6.0\}$~m/s. To cover recovery states and off-centerline dynamics that a perfect tracker would never visit, the nominal controller outputs are perturbed with Gaussian exploration noise, $a_t = \operatorname{clip}\big(a_t^{\mathrm{PP}} + \epsilon_t\big)$ with $\epsilon_t \sim \N\big(0, \diag(\sigma_\delta^2, \sigma_v^2)\big)$, $\sigma_\delta = 0.06$~rad, and $\sigma_v = 0.5$~m/s.

\subsection{Skill-Conditioned World Model}
\label{sec:model}

OPOSM is instantiated on LiDAR observations. All components act on a learned embedding $e_\eta(o)$ computed by a shared encoder $e_\eta : \R^{20} \to \R^{d_e}$. A \emph{skill} is a continuous latent vector $z \in \R^{d_z}$, $d_z = 16$, executed for a fixed macro-horizon of $T = 9$ low-level control steps. The model comprises four learned diagonal-Gaussian distributions.

\paragraph{Skill posterior $q_\phi$.}
The posterior infers the skill that explains a complete sub-trajectory $\tau_{0:T} = (o_{0:T}, a_{0:T-1})$:
\begin{equation}
q_\phi(z \mid \tau_{0:T}) = \N\!\big(z;\, \mu_\phi(\tau_{0:T}),\, \diag(\sigma_\phi^2(\tau_{0:T}))\big).
\end{equation}
Its input is the sequence $\big(e_\eta(o_0), a_0, \dots, a_{T-1}, e_\eta(o_T)\big)$, processed by a bidirectional GRU~\cite{cho2014learning}. The posterior uses hindsight and is needed only during training.

\paragraph{Skill prior $p_\omega$.}
The prior depends only on the initial observation,
\begin{equation}
p_\omega(z \mid o_0) = \N\!\big(z;\, \mu_\omega(e_\eta(o_0)),\, \diag(\sigma_\omega^2(e_\eta(o_0)))\big).
\end{equation}
It is trained to match the posterior through the KL term and enables skill sampling at inference time, when no future trajectory is available.

\paragraph{Low-level policy $\pi_\theta$.}
\begin{equation}
\pi_\theta(a_t \mid o_t, z) = \N\!\big(a_t;\, \mu_\theta(e_\eta(o_t), z),\, \diag(\sigma_\theta^2(e_\eta(o_t), z))\big).
\end{equation}
The policy is closed-loop: it observes the current scan $o_t$ at every step while a skill executes. The action-sequence likelihood factorizes as $\log \pi_\theta(a_{0:T-1} \mid o_{0:T-1}, z) = \sum_{t=0}^{T-1} \log \pi_\theta(a_t \mid o_t, z)$.

\paragraph{Temporally abstract world model $p_\xi$.}
\begin{equation}
p_\xi(o_T \mid o_0, z) = \N\!\big(o_T;\, \mu_\xi(e_\eta(o_0), z),\, \diag(\sigma_\xi^2(e_\eta(o_0), z))\big)
\end{equation}
predicts the terminal LiDAR scan $o_T$ directly from the initial scan and the skill, jumping over the macro-horizon without autoregressive rollout~\cite{freed2023learning}, in contrast to one-step latent models~\cite{ha2018world,hafner2020dream}.

\paragraph{Implementation.}
All networks are multilayer perceptrons (MLPs); variance heads use a softplus output. Table~\ref{tab:hparams} summarizes the settings.

\subsection{Learning Objective and Training}
\label{sec:training}

Instantiating~\eqref{eq:elbo} with the components above, the ELBO for a sub-trajectory is
\begin{equation}
\begin{split}
\mathcal{L} = \E\Big[&\E_{q_\phi}\Big[\sum_{t=0}^{T-1}\log \pi_\theta(a_t\mid o_t,z) + \log p_\xi(o_T\mid o_0,z)\Big]\\
&- \KL\big(q_\phi(z\mid\tau_{0:T})\,\|\,p_\omega(z\mid o_0)\big)\Big].
\end{split}
\label{eq:elbo_ours}
\end{equation}
Following Freed et al.~\cite{freed2023learning}, \eqref{eq:elbo_ours} is not maximized jointly over all parameters, since this can lead the model to overestimate the causal influence of skills on future observations. Because $z$ affects observations only through actions, the true posterior is
\begin{equation}
p(z \mid \tau_{0:T}) = \frac{1}{\eta}\, p_\omega(z \mid o_0)\prod_{t=0}^{T-1}\pi_\theta(a_t \mid o_t, z),
\label{eq:true_post}
\end{equation}
with normalization constant $\eta$. Two steps are alternated, sampling $z = \mu_\phi + \sigma_\phi \odot \epsilon$, $\epsilon \sim \N(0, I)$, via the reparameterization trick~\cite{kingma2014auto}.

\emph{E-step} (update $\phi$ only): minimize $\KL\big(q_\phi \,\|\, p(z\mid\tau_{0:T})\big)$, which up to a constant equals
\begin{equation}
\begin{split}
\mathcal{L}_E(\phi) = -\E\Big[&\sum_{t=0}^{T-1}\log \pi_\theta(a_t\mid o_t,z) + \log p_\omega(z\mid o_0)\\
&- \log q_\phi(z\mid\tau_{0:T})\Big],
\end{split}
\end{equation}
with $\pi_\theta$ and $p_\omega$ fixed.

\begin{figure*}[!t]
\centering
\includegraphics[width=0.9\textwidth]{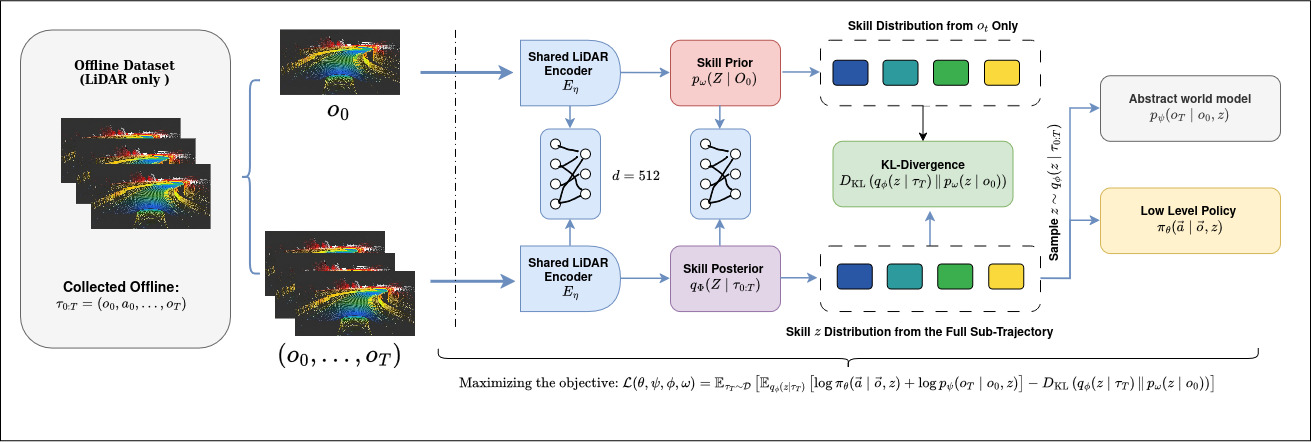}
\caption{Offline training pipeline. A sub-trajectory $\tau_{0:T}$ from $\mathcal{D}_{\text{offline}}$ is encoded and passed to the posterior $q_\phi$ to sample a skill $z$, which trains the policy $\pi_\theta$, prior $p_\omega$, and world model $p_\xi$ (E- and M-steps alternate).}
\label{fig:train_arch}
\end{figure*}

\emph{M-step} (update $\theta,\xi,\omega,\eta$ only): maximize~\eqref{eq:elbo_ours} with $q_\phi$ fixed. Treating $z \sim q_\phi$ as a constant, this reduces to
\begin{equation}
\begin{split}
\mathcal{L}_M = -\E\Big[&\sum_{t=0}^{T-1}\log \pi_\theta(a_t\mid o_t,z) + \log p_\xi(o_T\mid o_0,z)\\
&+ \log p_\omega(z\mid o_0)\Big].
\end{split}
\end{equation}
Each iteration performs one E-step and one M-step on a mini-batch of sub-trajectories sampled uniformly from $\mathcal{D}_{\text{offline}}$ using Adam (Fig.~\ref{fig:train_arch} and Algorithm~\ref{alg:train}).

\begin{algorithm}[t]
\caption{Offline training of the skill-conditioned world model}
\label{alg:train}
\small
\begin{algorithmic}[1]
\Require Dataset $\mathcal{D}_{\text{offline}}$, horizon $T$, batch size $B$
\While{not converged}
  \State Sample $B$ sub-trajectories $\tau_{0:T}^{(i)} \sim \mathcal{D}_{\text{offline}}$
  \State Sample $z^{(i)} \sim q_\phi(\cdot \mid \tau_{0:T}^{(i)})$ (reparameterized)
  \State \textbf{E-step:} update $\phi$ on $\mathcal{L}_E$
  \State Resample $z^{(i)} \sim q_\phi$; stop gradients through $\phi$
  \State \textbf{M-step:} update $(\theta,\xi,\omega,\eta)$ on $\mathcal{L}_M$
\EndWhile
\end{algorithmic}
\end{algorithm}

\subsection{Planning and Inference}
\label{sec:planning}
\label{sec:cem}

A world model is most useful when it is used to \emph{optimize behavior at test time}, as in DINO-WM~\cite{zhou2024dinowm}, V-JEPA~2~\cite{assran2025vjepa2}, and OPOSM~\cite{freed2023learning}. Behavior is therefore optimized at inference time by planning with the cross-entropy method (CEM) through the trained TAWM.

\paragraph{Planning in whitened skill space.}
At each re-planning step, given the current observation $o_t$, the planner searches for a sequence of $L$ skills. Following~\cite{freed2023learning}, it optimizes ``whitened'' variables $\epsilon_{1:L}$, $\epsilon_l \in \R^{d_z}$, mapped to skills through the learned prior,
\begin{equation}
z_l = \mu_\omega\big(e_\eta(\hat o_{l-1})\big) + \sigma_\omega\big(e_\eta(\hat o_{l-1})\big) \odot \epsilon_l,
\end{equation}
with $\hat o_0 = o_t$. Thus $\epsilon_l = \bm{0}$ corresponds to the prior mean, and the search is centered on behaviors well supported by the data. The sampling distribution over $\epsilon_{1:L}$ is initialized as $\N(0, I)$, equivalent to sampling skills from the prior.

\paragraph{Imagined rollout.}
Each candidate $k$ is evaluated by recursively applying the TAWM, $\hat o_l^{(k)} = \mu_\xi\big(e_\eta(\hat o_{l-1}^{(k)}), z_l^{(k)}\big)$, clipped to $[0, R_{\max}]$, for $l = 1,\dots,L$. Each application predicts the terminal scan of an entire $T$-step skill, so a plan covering $L \cdot T$ control steps requires only $L$ model calls.

\paragraph{Map-free clearance reward.}
Predicted scans are scored with a reward computed from LiDAR only~\cite{rubinstein1999cross,deboer2005tutorial}:
\begin{equation}
\begin{split}
R_{\text{lidar}} = \sum_{l=1}^{L}\Big(& w_f\, \overline{\hat o}_{l,\text{fwd}} - w_s \big|\overline{\hat o}_{l,\text{left}} - \overline{\hat o}_{l,\text{right}}\big|\\
&- P_{\text{coll}}\, \mathbf{1}\big[\min(\hat o_{l}) < d_{\text{safe}}\big]\Big),
\end{split}
\label{eq:reward}
\end{equation}
where $\overline{\hat o}$ denotes the mean over a beam subset (candidate index omitted), $\hat o_{l,\text{fwd}}$ are the beams in the central $30\%$ forward sector, $\hat o_{l,\text{left}}$ and $\hat o_{l,\text{right}}$ are the beams on the left and right sides, $w_f = 1.0$, $w_s = 0.2$, $d_{\text{safe}} = 0.35$~m, and $P_{\text{coll}} = 100.0$. The terms reward forward open space, penalize lateral asymmetry (a proxy for drifting toward one wall), and penalize predicted proximity to obstacles, respectively.

\paragraph{CEM update and execution.}
At each CEM iteration, $N_c$ candidate sequences are sampled from a diagonal Gaussian over $\epsilon_{1:L}$ and ranked by~\eqref{eq:reward}; the mean and variance are refit to the top $N_e$ elites. After $N_{\text{iter}}$ iterations, the first element of the best plan is converted to a skill $z_1^\ast$ and passed to the low-level policy, which executes it in closed loop for $T$ steps. A new observation is then acquired and the plan is recomputed (receding horizon), which compensates for model errors~\cite{freed2023learning}. Algorithm~\ref{alg:cem} summarizes the procedure.

\begin{algorithm}[t]
\caption{CEM over skills}
\label{alg:cem}
\small
\begin{algorithmic}[1]
\Require $e_\eta, p_\omega, p_\xi, \pi_\theta$; $L$, $N_c$, $N_e$, $N_{\text{iter}}$
\While{episode not finished}
  \State Observe $o_t$; $m \gets \bm{0}$, $S \gets I$
  \For{$j = 1,\dots,N_{\text{iter}}$}
    \State Sample $\epsilon^{(k)}_{1:L} \sim \N(m, S)$, $k=1,\dots,N_c$
    \For{each candidate $k$}
      \State $\hat o_0 \gets o_t$
      \For{$l = 1,\dots,L$}
        \State $z_l \gets \mu_\omega(e_\eta(\hat o_{l-1})) + \sigma_\omega(e_\eta(\hat o_{l-1}))\odot\epsilon_l^{(k)}$
        \State $\hat o_l \gets \mu_\xi(e_\eta(\hat o_{l-1}), z_l)$
      \EndFor
      \State $R^{(k)} \gets R_{\text{lidar}}(\hat o_{1:L})$ via Eq.~\eqref{eq:reward}
    \EndFor
    \State Refit $m, S$ to the $N_e$ elites with highest $R^{(k)}$
  \EndFor
  \State $z^\ast \gets \mu_\omega(e_\eta(o_t)) + \sigma_\omega(e_\eta(o_t)) \odot m_1$
  \State Execute $a_t \sim \pi_\theta(\cdot \mid o_t, z^\ast)$ for $T$ steps
\EndWhile
\end{algorithmic}
\end{algorithm}

\section{Experiments}
\label{sec:experiments}

\subsection{Experimental Setup}
\label{sec:setup}

\begin{figure*}[!t]
\centering
\setlength{\tabcolsep}{2pt}
\begin{tabular}{ccc|cc}
  \multicolumn{3}{c|}{\scriptsize\textbf{Training}} &
  \multicolumn{2}{c}{\scriptsize\textbf{Held-out}} \\[2pt]
  \includegraphics[width=0.17\linewidth]{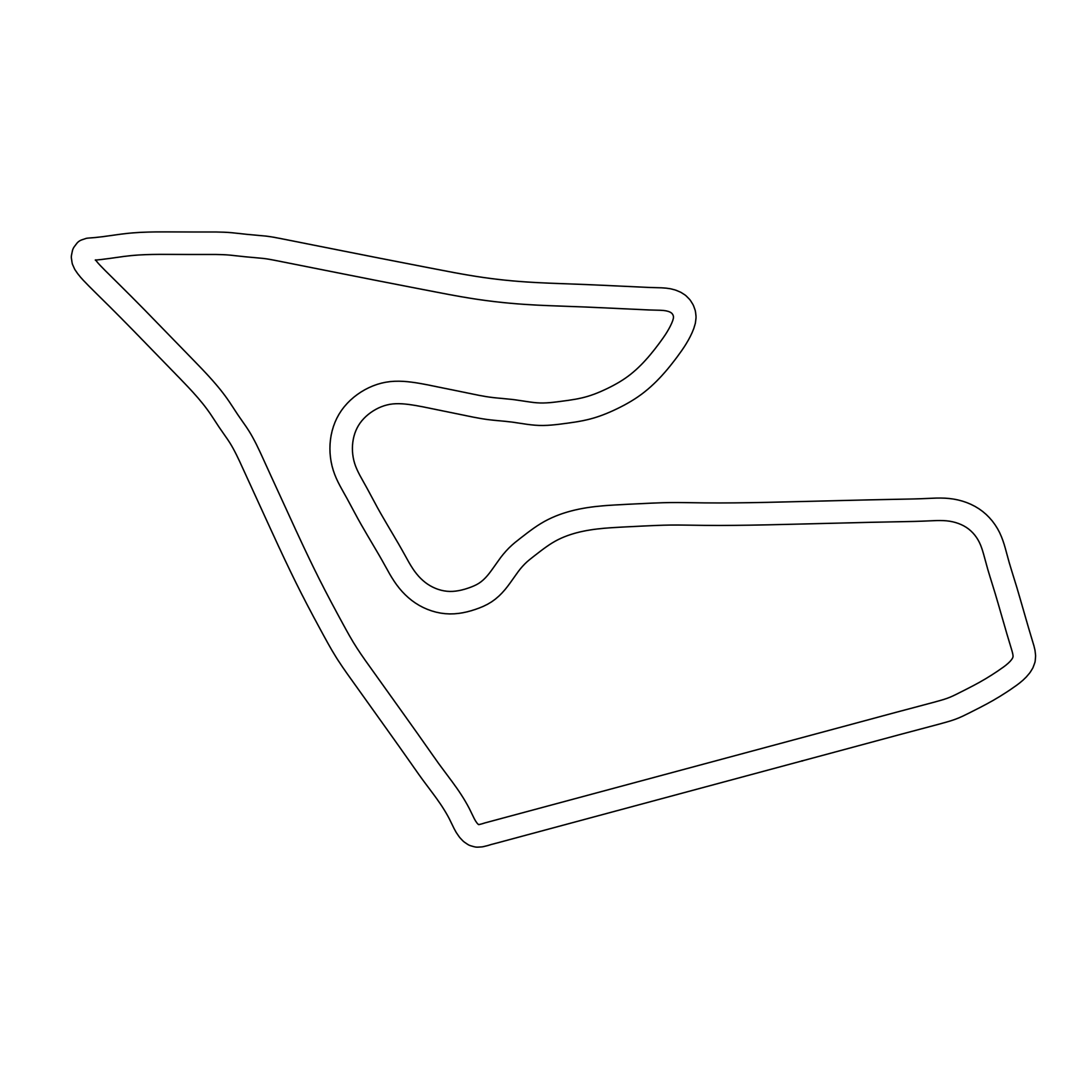} &
  \includegraphics[width=0.17\linewidth]{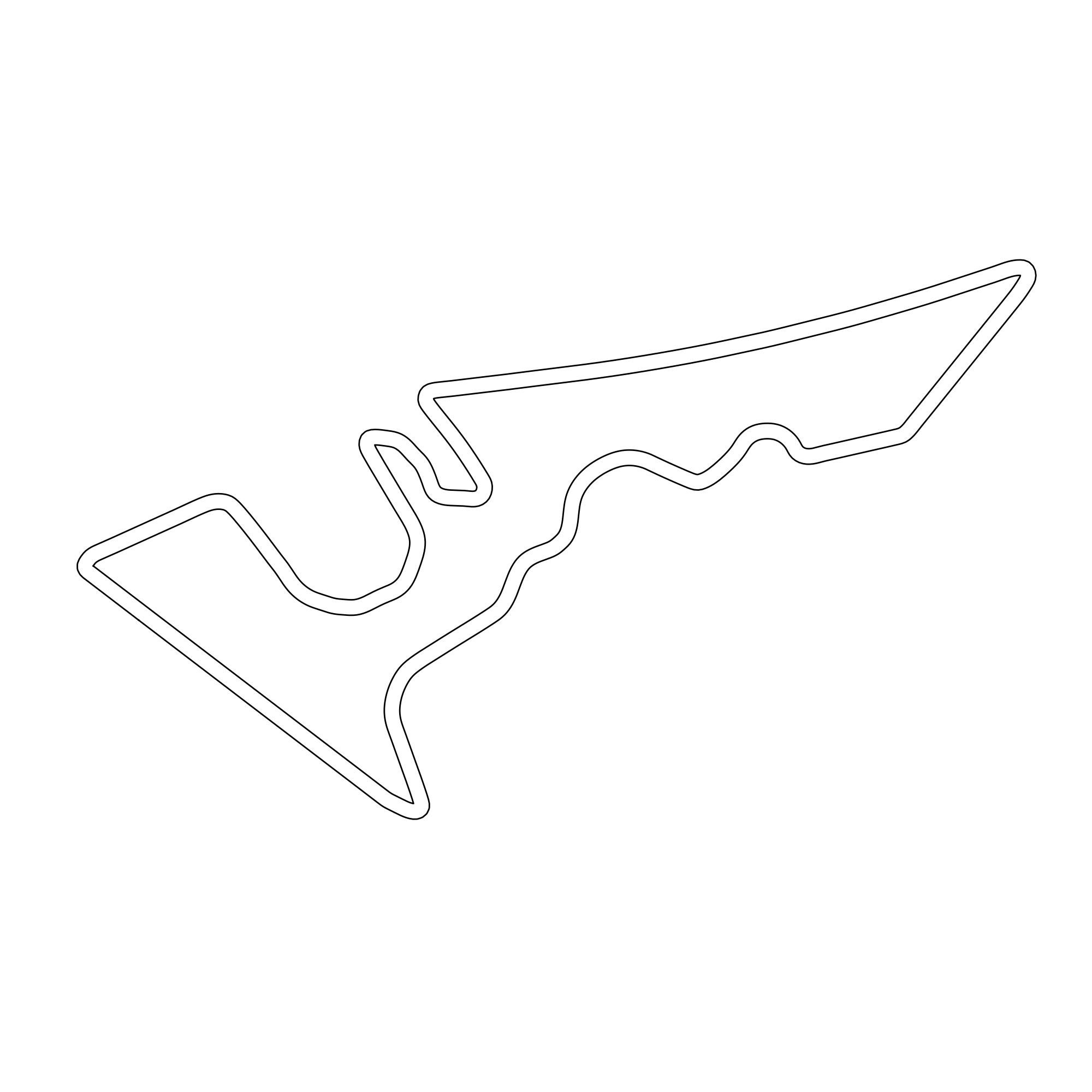} &
  \includegraphics[width=0.17\linewidth]{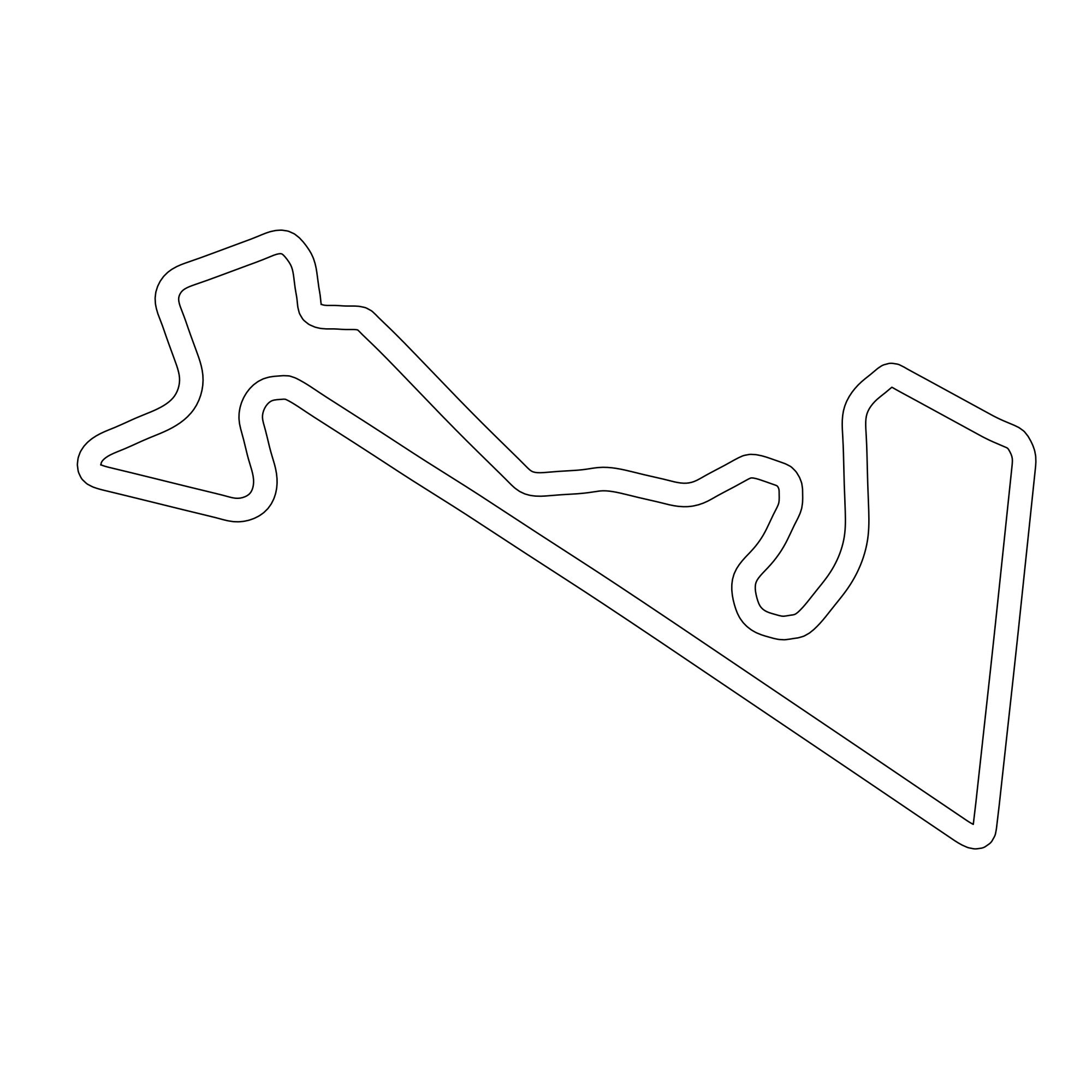} &
  \includegraphics[width=0.17\linewidth]{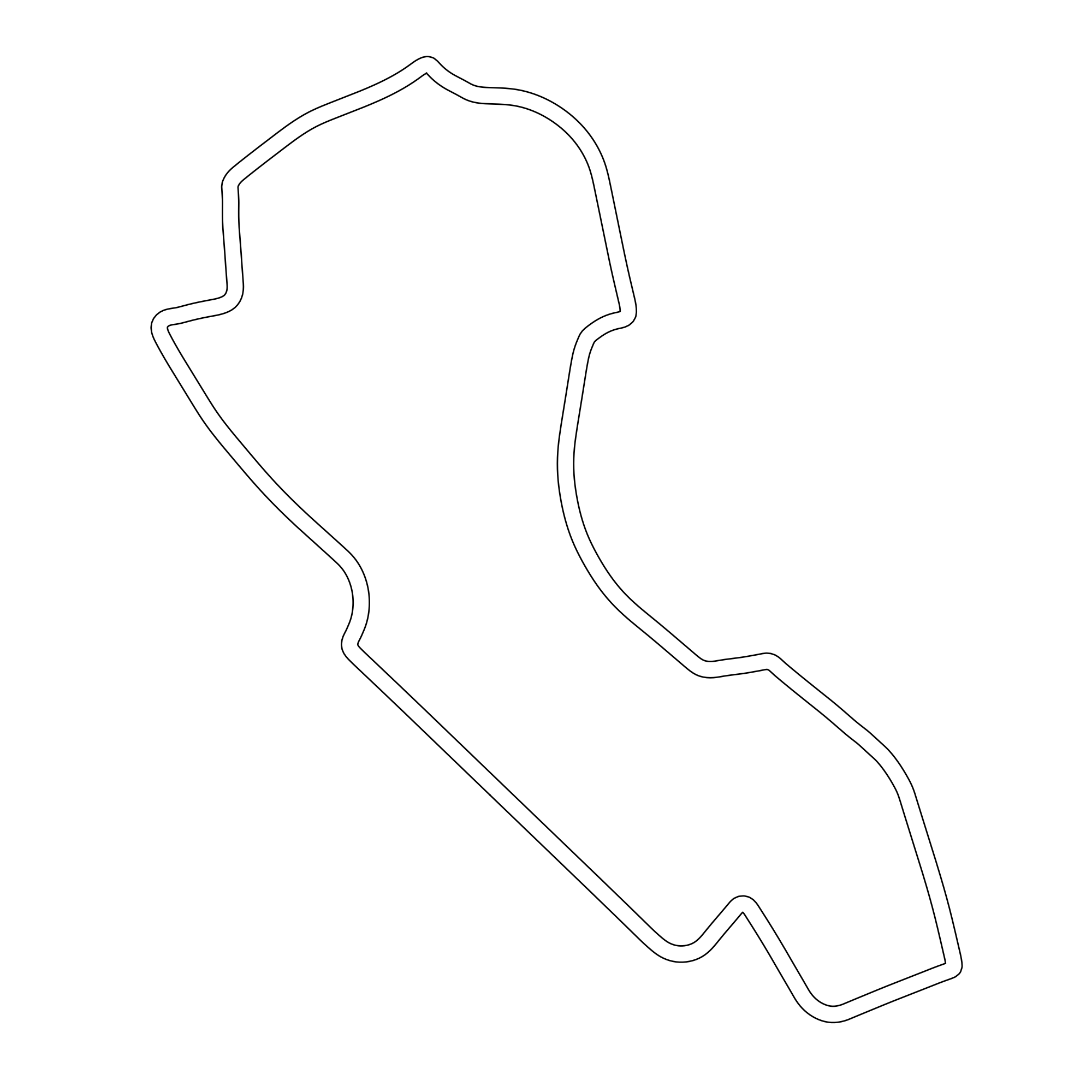} &
  \includegraphics[width=0.17\linewidth]{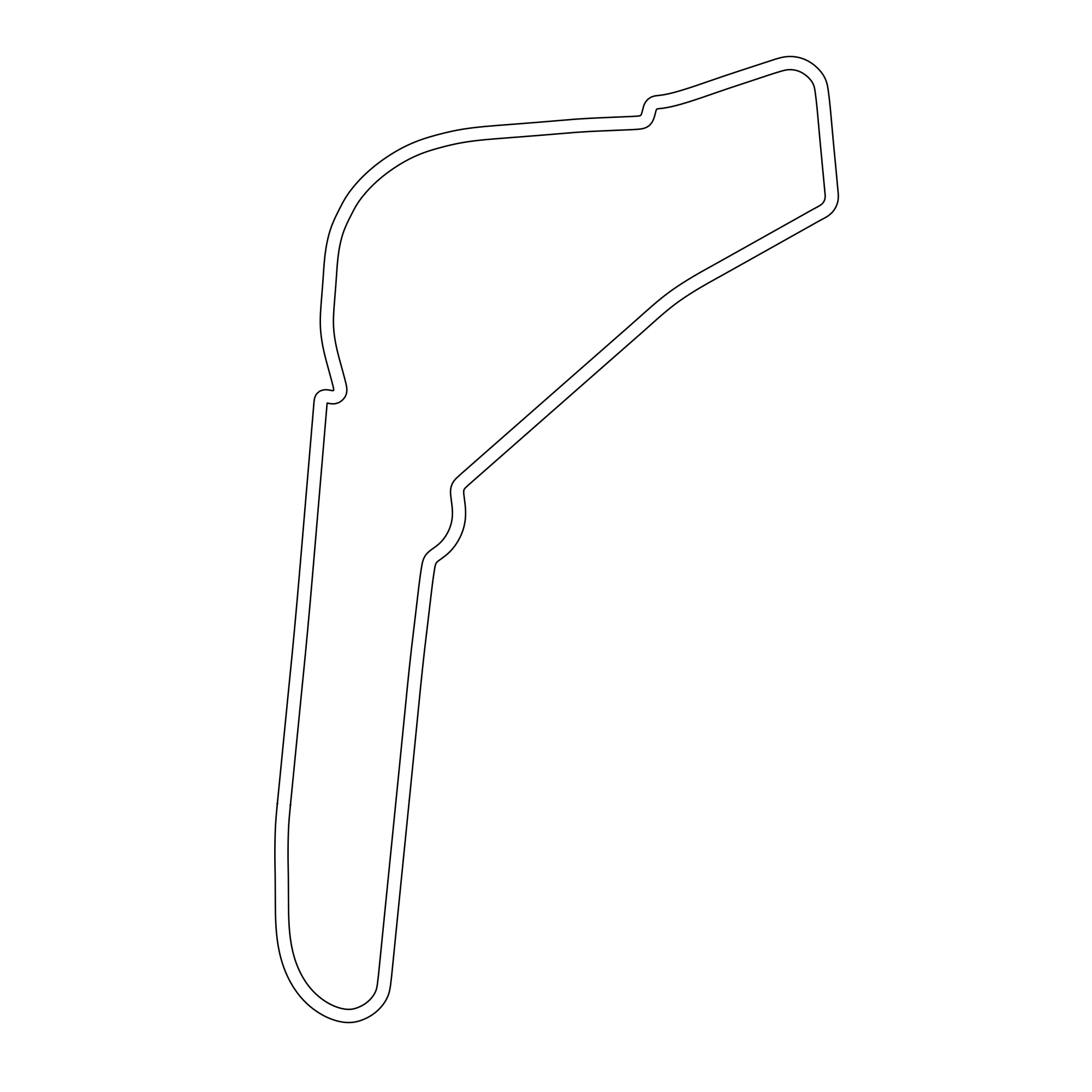} \\
  \scriptsize Spielberg & \scriptsize Austin & \scriptsize Moscow Raceway &
  \scriptsize Melbourne & \scriptsize Monza
\end{tabular}
\caption{Training maps and examples of held-out evaluation maps.}
\label{fig:maps}
\end{figure*}

\paragraph{Simulator.}
Evaluation is performed in the F1TENTH Gym simulator~\cite{okelly2020f1tenth}, which follows the OpenAI Gym interface~\cite{brockman2016openai}. LiDAR scans are generated by ray casting against the map with zero-mean Gaussian range noise of standard deviation $0.01$~m. Vehicle dynamics follow a single-track model~\cite{rajamani2011vehicle,althoff2017commonroad} integrated with a $0.01$~s timestep, and the controller receives one observation and issues one action every $0.05$~s ($20$~Hz). Scans are clipped to a $10$~m maximum range. Figure~\ref{fig:maps} shows the training maps and examples of held-out maps.

\paragraph{Offline data and model.}
Up to $1000$ episodes of $30$~s are collected on each of the three training maps using a Pure Pursuit controller~\cite{coulter1992implementation} with target speeds drawn from $\{4,5,6\}$~m/s. Independent Gaussian exploration noise has standard deviation $0.06$~rad for steering and $0.5$~m/s for speed. The model uses a $16$-dimensional skill, $10$-observation sub-trajectories ($9$ control transitions), hidden width $128$, a bidirectional GRU~\cite{cho2014learning} with hidden size $128$ for the posterior, and a $128$-dimensional LiDAR embedding. Training is performed with causal EM~\cite{freed2023learning} using Adam~\cite{kingma2015adam}, batch size $128$, learning rate $10^{-4}$ for both E- and M-steps, and gradient clipping at $5.0$. The evaluated checkpoint was trained for more than $10^6$ steps. At test time, the planner uses the learned skill prior, low-level policy, and TAWM; no online updates are performed.

\paragraph{Planning settings.}
The default planner optimizes a sequence of $L=2$ skills using $N_c=256$ candidates, retains the top $10\%$ as elites, and runs $N_{\text{iter}}=5$ CEM iterations~\cite{rubinstein1999cross,deboer2005tutorial}. The initial standard deviation in whitened skill space~\cite{freed2023learning} is $1.0$. One skill ($9$ low-level steps) is executed before replanning. Planning uses the map-free LiDAR reward of Eq.~\eqref{eq:reward}. An episode is limited to $300$ executed skills and at most one lap.

\paragraph{Baselines.}
The comparison is made against two task-reward baselines, one online and one offline, both implemented in the same simulator and observing the same $130$-dimensional vector: $128$ LiDAR ranges normalized by the $10$~m maximum range, the normalized linear speed, and the normalized steering angle. Both output normalized steering and target speed, and evaluation actions are deterministic. Their task reward is the per-step reward
\begin{equation}
\begin{split}
r_t ={}& \Delta s_t - 0.15 e_t + 0.02\max(v_t,0) - 0.01\\
& + 50\,\mathbb{1}_{\mathrm{lap}} - 80\,\mathbb{1}_{\mathrm{collision}},
\end{split}
\label{eq:ppo_reward}
\end{equation}
where $\Delta s_t$ is the forward centerline progress clipped to $[-2,2]$~m per control step, $e_t$ is the cross-track distance (m), and $v_t$ is the speed (m/s). The constant $0.01$ is a time cost of $0.2$ per simulated second at $20$~Hz. In contrast to OPOSM, which is trained offline without task rewards~\cite{levine2020offline}, both baselines require this reward.

The \emph{online} baseline is recurrent PPO (PPO-LSTM)~\cite{schulman2017proximal,hochreiter1997long} from Stable-Baselines3 Contrib~\cite{raffin2021stable}. It is trained online for $1$M environment steps on the three training maps with randomized starts, using one environment per map. The policy and value networks each have a single-layer LSTM with $128$ hidden units followed by a $128$-unit hidden layer. PPO uses a rollout length of $4096$ steps, batch size $512$, learning rate $2.5\times10^{-4}$, discount $\gamma=0.995$, GAE $\lambda=0.95$, clip range $0.2$, entropy coefficient $0.01$, and a target KL of $0.03$. The recurrent state is reset at the start of each episode.

The \emph{offline} baseline is Implicit Q-Learning (IQL)~\cite{kostrikov2022offline}, which learns an expectile value function and extracts a policy by advantage-weighted regression, without environment interaction during optimization. It is trained on a fixed dataset of $1000$ episodes per training map ($3000$ in total), collected by the same Pure Pursuit controller as in Sec.~\ref{sec:data}, with target speeds in $\{4,5,6\}$~m/s and Gaussian action noise of standard deviation $0.06$, and labeled with the reward above. The actor, critics, and value function are MLPs with two hidden layers of $256$ units; training uses $100{,}000$ updates with batch size $256$, learning rate $3\times10^{-4}$, $\gamma=0.99$, expectile $0.7$, advantage temperature $3.0$, and target-network rate $0.005$.

\paragraph{Evaluation protocol.}
One OPOSM checkpoint, one PPO-LSTM checkpoint, and one IQL checkpoint are evaluated on the same $19$ held-out maps with seeds $0$--$2$, yielding $57$ episodes per method. Each seed selects a centerline start position, and all methods use the same seeded position and track-aligned heading. Episodes are limited to $120$~s. An episode succeeds if the vehicle completes at least one lap from the seeded start, detected by a wrap-around in centerline progress. Success rate, collision rate, and mean lap time (with standard deviation) are reported over successful episodes only.

\begin{table*}[!t]
\centering
\caption{CEM inference settings and ablation results on a subset of $15$ held-out episodes. Lap time is averaged over successful episodes. The best value in each result column is shaded.}
\label{tab:ablation_settings}
\begin{tabular}{lcccccc}
\toprule
Setting & $L$ & Population & Iterations & Replan interval & Completion $\uparrow$ & Lap time (s) $\downarrow$ \\
\midrule
Default & 2 & 256 & 5 & 1 skill & \best{13/15 (86.7\%)} & $20.56 \pm 13.77$ \\
Big Population & 2 & 512 & 5 & 1 skill & 10/15 (66.7\%) & \best{$18.95 \pm 12.38$} \\
Shorter plan & 1 & 512 & 5 & 1 skill & 12/15 (80.0\%) & $20.51 \pm 13.30$ \\
Half CEM iterations & 2 & 512 & 2 & 1 skill & 12/15 (80.0\%) & $20.55 \pm 13.39$ \\
Replan every 2 skills & 2 & 512 & 5 & 2 skills & 11/15 (73.3\%) & $19.55 \pm 13.63$ \\
\bottomrule
\end{tabular}
\end{table*}

\subsection{Comparison with Online and Offline Baselines on Held-out Maps}
\label{sec:results_main}

Table~\ref{tab:main} summarizes performance over all held-out maps. OPOSM with CEM has the highest success rate ($82.5\%$), ahead of the offline baseline IQL ($66.7\%$) and the online baseline PPO-LSTM ($42.1\%$). It also collides substantially less often than IQL ($17.5\%$ vs.\ $33.3\%$). PPO-LSTM has the lowest collision rate ($15.8\%$), slightly below OPOSM, but this comes with far fewer completed laps: $24$ of its $57$ episodes end with neither a completed lap nor a collision, i.e., they run out of time. Successful laps are also much faster with OPOSM ($21.8$~s) than with IQL ($77.1$~s) or PPO-LSTM ($99.3$~s). Lap times are computed over successful episodes only and therefore must not be read as unconditional episode times; their large spread for OPOSM partly reflects the different lengths of the held-out tracks. These results use one checkpoint per method and three evaluation starts per map.

\begin{table}[!t]
\centering
\caption{Held-out evaluation on $19$ maps with three seeds per map ($57$ episodes per method). Lap time is averaged over successful episodes. The best value in each column is shaded.}
\label{tab:main}
\small
\resizebox{\columnwidth}{!}{%
\begin{tabular}{llccc}
\toprule
Method & Training & Success $\uparrow$ & Collisions $\downarrow$ & Lap time (s) $\downarrow$ \\
\midrule
PPO-LSTM & Online RL & 24/57 (42.1\%) & \best{9/57 (15.8\%)}$^{\dagger}$ & $99.31 \pm 10.73$ \\
IQL & Offline RL & 38/57 (66.7\%) & 19/57 (33.3\%) & $77.11 \pm 13.61$ \\
OPOSM + CEM & Offline, reward-free & \best{47/57 (82.5\%)} & 10/57 (17.5\%) & \best{$21.80 \pm 14.40$} \\
\bottomrule
\end{tabular}}
\vspace{2pt}
\parbox{\columnwidth}{\footnotesize
$^{\dagger}$ Although PPO-LSTM achieves the lowest collision rate, it often remains stationary for extended periods without taking effective actions, contributing to its lower success rate and longer lap times.}
\end{table}

\subsection{Ablation of the Inference Procedure}
\label{sec:ablation}

To assess the effect of CEM parameters at inference, the same world model is evaluated under several planner configurations (Table~\ref{tab:ablation_settings}), where $L$ denotes the planning horizon. This ablation uses a subset of $15$ episodes on held-out maps (training maps excluded) rather than the full evaluation set. Completion varies from $66.7\%$ to $86.7\%$ across settings.

Interestingly, halving the population achieves a higher completion rate than the bigger population while increasing the successful lap time. This is attributed to the effect of model errors on candidate evaluation: considering a larger population exposes CEM to a greater number of predicted trajectories, including many whose rewards are unreliable because of model errors. The resulting candidates can inject noise into the elite set, which slightly degrades completion behavior even though the increased search effort still favors faster laps when it succeeds.

\subsection{LiDAR Imagination Maps}
\label{sec:imagination}

\begin{figure*}[!t]
\centering
\begin{subfigure}[t]{0.32\linewidth}
  \centering
  \includegraphics[width=\linewidth,height=4cm,keepaspectratio]{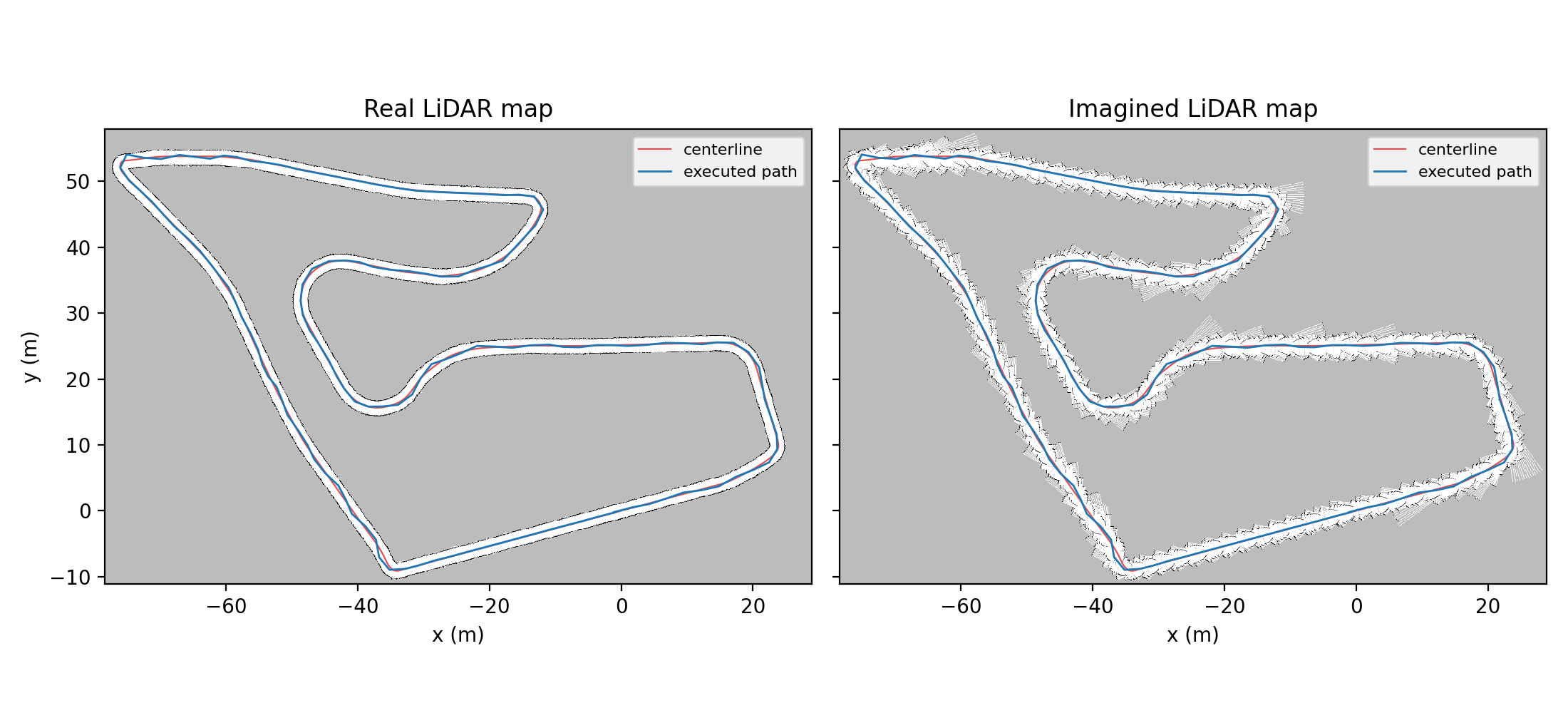}
  \caption*{\scriptsize Spielberg}
\end{subfigure}\hfill
\begin{subfigure}[t]{0.32\linewidth}
  \centering
  \includegraphics[width=\linewidth,height=4cm,keepaspectratio]{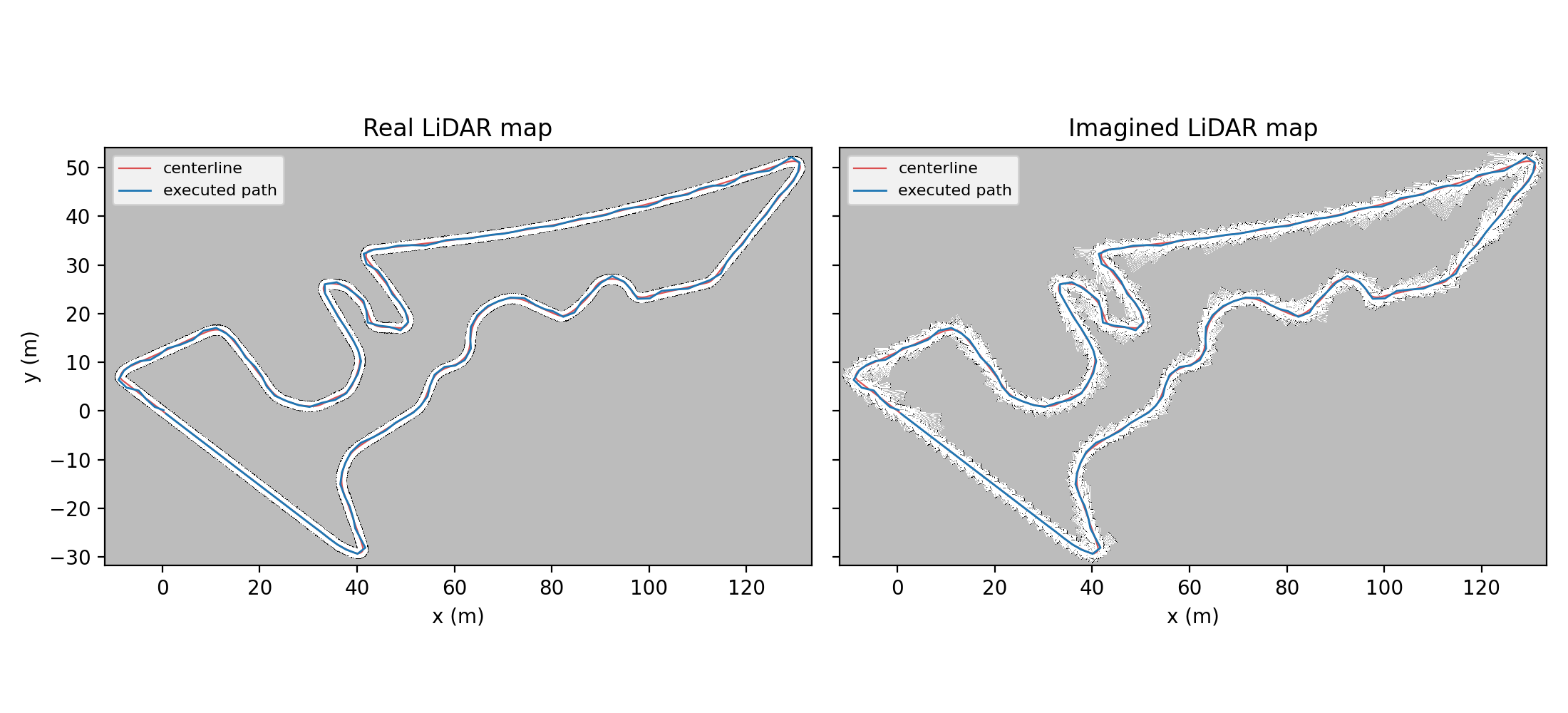}
  \caption*{\scriptsize Austin}
\end{subfigure}\hfill
\begin{subfigure}[t]{0.32\linewidth}
  \centering
  \includegraphics[width=\linewidth,height=4cm,keepaspectratio]{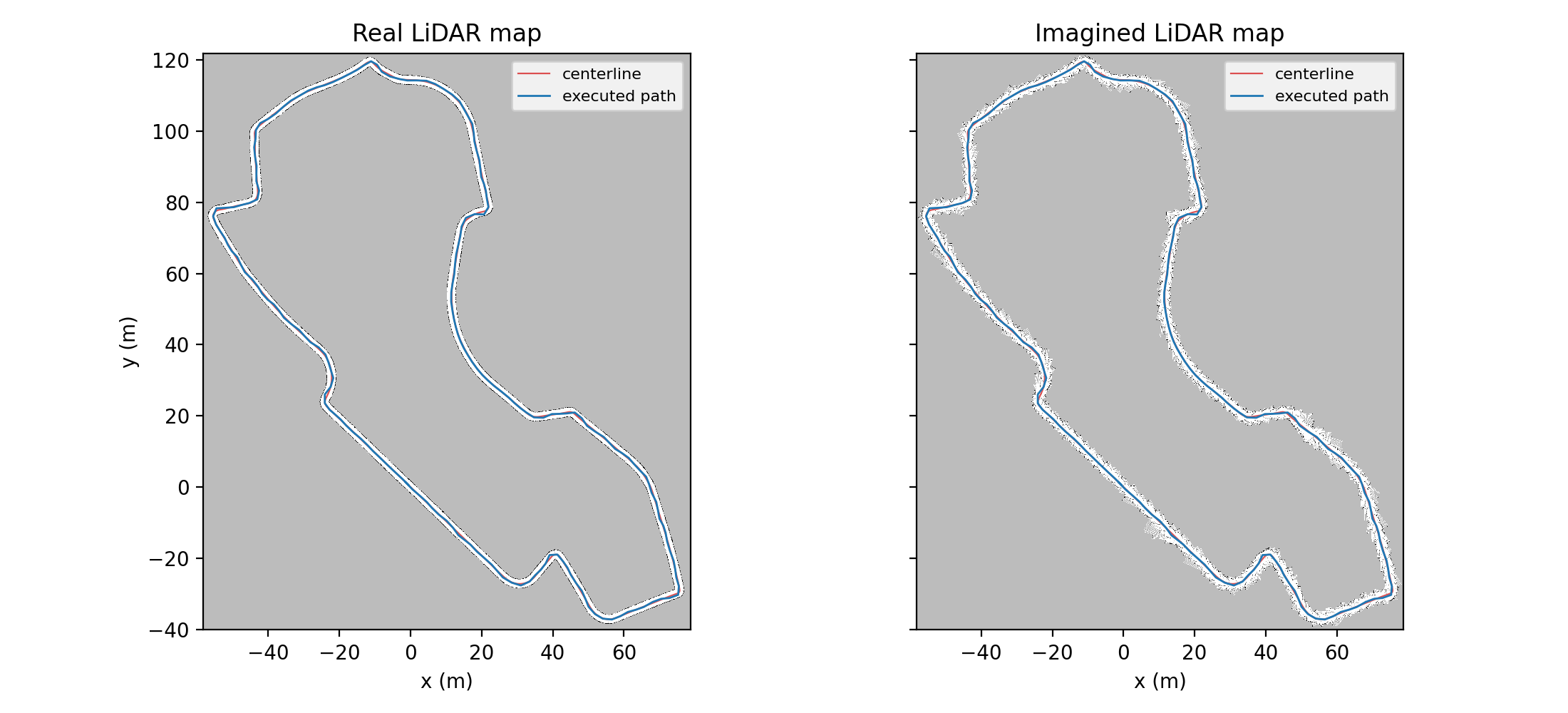}
  \caption*{\scriptsize Melbourne}
\end{subfigure}
\caption{Occupancy maps formed from real and imagined LiDAR scans along the executed trajectory.}
\label{fig:imagination}
\end{figure*}

To qualitatively assess the world model's imagination, the scan predicted at each executed skill boundary is compared with the real scan observed after executing that skill. Both are projected into occupancy maps using the vehicle's recorded poses and a fixed $10$~m scan range, which permits a direct comparison of predicted and observed geometry along the actual trajectory. Figure~\ref{fig:imagination} shows full-lap examples on Spielberg and Austin (training maps) and Melbourne (a held-out map). Structural consistency along walls and track boundaries indicates strong qualitative agreement, while localized differences highlight where predictions diverge from simulator observations. Notably, the model reconstructs track boundaries purely through imagination, consistent with the purpose of a world model---predicting future observations under candidate skill executions---and supporting its use for downstream planning.

\begin{table*}[!t]
\centering
\caption{Environment and model settings.}
\label{tab:hparams}
\begin{tabular}{ll}
\toprule
\textbf{Parameter} & \textbf{Value} \\
\midrule
LiDAR beams $D_{\text{lidar}}$ / FOV / $R_{\max}$ & 20 / $\pi$ rad / 10.0 m \\
Steering limit $\delta_{\max}$ / speed limit $v_{\max}$ & 0.4 rad / 8.0 m/s \\
Pure Pursuit target speeds & \{4.0, 5.0, 6.0\} m/s \\
Exploration noise $\sigma_\delta$ / $\sigma_v$ & 0.06 rad / 0.5 m/s \\
Skill dimension $d_z$ / macro-horizon $T$ & 16 / 9 \\
Hidden width / embedding dim.\ / GRU hidden size & 128 / 128 / 128 \\
Reward weights $w_f$, $w_s$, $d_{\text{safe}}$, $P_{\text{coll}}$ & 1.0, 0.2, 0.35 m, 100.0 \\
Plan length $L$ / population $N_c$ / elites $N_e$ / iterations $N_{\text{iter}}$ & 2 / 256 / 10\% / 5 \\
Batch size / learning rate (E, M) / optimizer & 128 / $10^{-4}$, $10^{-4}$ / Adam \\
Gradient clipping & 5.0 \\
\bottomrule
\end{tabular}
\end{table*}

\section{Conclusion}
\label{sec:conclusion}

This work studied whether a world model learned entirely from pre-collected, reward-free trajectories can support collision-free autonomous racing from raw LiDAR alone. By adapting OPOSM to F1TENTH, a skill-conditioned temporally abstract world model was trained offline on data from three tracks, and planning over skills was performed at test time with CEM and a map-free LiDAR clearance reward, without any online training or explicit state estimation. On $19$ held-out tracks, the resulting agent completed $82.5\%$ of laps, outperforming both an online recurrent PPO agent (PPO-LSTM, $42.1\%$) and an offline IQL agent ($66.7\%$), while qualitative analysis showed that the model's imagined LiDAR scans reconstruct track geometry with strong agreement to the simulator. An ablation of the inference procedure further showed that planner configuration matters: halving the candidate population improved completion rate at a modest cost in lap time, suggesting that larger populations expose planning to reward predictions that are unreliable under model errors. These results indicate that offline, reward-free, temporally abstract world models are a promising direction for map-free racing that generalizes to unseen tracks. Future work should address several limitations of the proposed approach. First, evaluating the method on physical F1TENTH vehicles is essential to assess its sim-to-real transferability. Due to hardware constraints, the current evaluation was limited to simulation, leaving its performance in real-world environments an important open question. Second, incorporating visual observations alongside LiDAR could improve scene understanding and generalization. In particular, specialized vision components may complement LiDAR-based representations and provide information that is difficult to infer from range measurements alone. Third, the inference-time reward function warrants further investigation. The current objective relies on LiDAR-derived free-space information, which can assign high rewards to open regions beyond track boundaries, potentially encouraging unsafe behavior, particularly in collision scenarios. Developing more robust LiDAR-based objectives that explicitly account for track boundaries, collision risks, and safe driving behavior is therefore a promising direction. Finally, introducing obstacles into the track would provide a more challenging evaluation setting for assessing the robustness and generalization capabilities of the proposed approach.

\bibliographystyle{plainnat}
\bibliography{references}

@inproceedings{freed2023learning,
  author    = {Freed, Benjamin and Venkatraman, Siddarth and
               Sartoretti, Guillaume Adrien and Schneider, Jeff and
               Choset, Howie},
  title     = {Learning Temporally Abstract World Models without Online Experimentation},
  booktitle = {Proceedings of the 40th International Conference on Machine Learning},
  series    = {Proceedings of Machine Learning Research},
  volume    = {202},
  pages     = {10338--10356},
  year      = {2023},
  publisher = {PMLR}}

@inproceedings{ajay2021opal,
  author    = {Ajay, Anurag and Kumar, Aviral and Agrawal, Pulkit and Levine, Sergey and Nachum, Ofir},
  title     = {{OPAL}: Offline Primitive Discovery for Accelerating Offline Reinforcement Learning},
  booktitle = {International Conference on Learning Representations (ICLR)},
  year      = {2021}
}

@inproceedings{zhou2021plas,
  author    = {Zhou, Wenxuan and Bajracharya, Sujay and Held, David},
  title     = {{PLAS}: Latent Action Space for Offline Reinforcement Learning},
  booktitle = {Conference on Robot Learning (CoRL)},
  series    = {Proceedings of Machine Learning Research},
  volume    = {155},
  pages     = {1719--1735},
  year      = {2021},
  publisher = {PMLR}
}

@inproceedings{pertsch2021accelerating,
  author    = {Pertsch, Karl and Lee, Youngwoon and Lim, Joseph J.},
  title     = {Accelerating Reinforcement Learning with Learned Skill Priors},
  booktitle = {Conference on Robot Learning (CoRL)},
  series    = {Proceedings of Machine Learning Research},
  volume    = {155},
  pages     = {188--204},
  year      = {2021},
  publisher = {PMLR}
}

@inproceedings{shi2022skimo,
  author    = {Shi, Lucy Xiaoyang and Lim, Joseph J. and Lee, Youngwoon},
  title     = {Skill-Based Model-Based Reinforcement Learning},
  booktitle = {Conference on Robot Learning (CoRL)},
  year      = {2022}
}

@inproceedings{sharma2020dads,
  author    = {Sharma, Archit and Gu, Shixiang and Levine, Sergey and Kumar, Vikash and Hausman, Karol},
  title     = {Dynamics-Aware Unsupervised Discovery of Skills},
  booktitle = {International Conference on Learning Representations (ICLR)},
  year      = {2020}
}

@article{sutton1999between,
  author  = {Sutton, Richard S. and Precup, Doina and Singh, Satinder},
  title   = {Between {MDPs} and Semi-{MDPs}: A Framework for Temporal Abstraction in Reinforcement Learning},
  journal = {Artificial Intelligence},
  volume  = {112},
  number  = {1--2},
  pages   = {181--211},
  year    = {1999}
}

@inproceedings{kingma2014auto,
  author    = {Kingma, Diederik P. and Welling, Max},
  title     = {Auto-Encoding Variational {B}ayes},
  booktitle = {International Conference on Learning Representations (ICLR)},
  year      = {2014}
}

@article{levine2020offline,
  author  = {Levine, Sergey and Kumar, Aviral and Tucker, George and Fu, Justin},
  title   = {Offline Reinforcement Learning: Tutorial, Review, and Perspectives on Open Problems},
  journal = {arXiv preprint arXiv:2005.01643},
  year    = {2020}
}

@inproceedings{fujimoto2019off,
  author    = {Fujimoto, Scott and Meger, David and Precup, Doina},
  title     = {Off-Policy Deep Reinforcement Learning without Exploration},
  booktitle = {International Conference on Machine Learning (ICML)},
  year      = {2019}
}

@inproceedings{kumar2020conservative,
  author    = {Kumar, Aviral and Zhou, Aurick and Tucker, George and Levine, Sergey},
  title     = {Conservative {Q}-Learning for Offline Reinforcement Learning},
  booktitle = {Advances in Neural Information Processing Systems (NeurIPS)},
  volume    = {33},
  pages     = {1179--1191},
  year      = {2020}
}

@inproceedings{kidambi2020morel,
  author    = {Kidambi, Rahul and Rajeswaran, Aravind and Netrapalli, Praneeth and Joachims, Thorsten},
  title     = {{MOReL}: Model-Based Offline Reinforcement Learning},
  booktitle = {Advances in Neural Information Processing Systems (NeurIPS)},
  volume    = {33},
  pages     = {21810--21823},
  year      = {2020}
}

@inproceedings{yu2020mopo,
  author    = {Yu, Tianhe and Thomas, Garrett and Yu, Lantao and Ermon, Stefano and Zou, James Y. and Levine, Sergey and Finn, Chelsea and Ma, Tengyu},
  title     = {{MOPO}: Model-Based Offline Policy Optimization},
  booktitle = {Advances in Neural Information Processing Systems (NeurIPS)},
  volume    = {33},
  pages     = {14129--14142},
  year      = {2020}
}

@article{ha2018world,
  author  = {Ha, David and Schmidhuber, J{\"u}rgen},
  title   = {World Models},
  journal = {arXiv preprint arXiv:1803.10122},
  year    = {2018}
}

@inproceedings{hafner2020dream,
  author    = {Hafner, Danijar and Lillicrap, Timothy and Ba, Jimmy and Norouzi, Mohammad},
  title     = {Dream to Control: Learning Behaviors by Latent Imagination},
  booktitle = {International Conference on Learning Representations (ICLR)},
  year      = {2020}
}

@inproceedings{hafner2021mastering,
  author    = {Hafner, Danijar and Lillicrap, Timothy and Norouzi, Mohammad and Ba, Jimmy},
  title     = {Mastering {Atari} with Discrete World Models},
  booktitle = {International Conference on Learning Representations (ICLR)},
  year      = {2021}
}

@inproceedings{hafner2019learning,
  author    = {Hafner, Danijar and Lillicrap, Timothy and Fischer, Ian and Villegas, Ruben and Ha, David and Lee, Honglak and Davidson, James},
  title     = {Learning Latent Dynamics for Planning from Pixels},
  booktitle = {International Conference on Machine Learning (ICML)},
  year      = {2019}
}

@article{zhou2024dinowm,
  author  = {Zhou, Gaoyue and Pan, Hengkai and LeCun, Yann and Pinto, Lerrel},
  title   = {{DINO-WM}: World Models on Pre-trained Visual Features Enable Zero-shot Planning},
  journal = {arXiv preprint arXiv:2411.04983},
  year    = {2024}
}

@article{assran2025vjepa2,
      author={Assran, Mido and Bardes, Adrien and Fan, David and Garrido, Quentin and Howes, Russell and Komeili, Mojtaba and Muckley, Matthew and Rizvi, Ammar and Roberts, Claire and Sinha, Koustuv and Zholus, Artem and Arnaud, Sergio and Gejji, Abha and Martin, Ada and Hogan, Francois Robert and Dugas, Daniel and Bojanowski, Piotr and Khalidov, Vasil and Labatut, Patrick and Massa, Francisco and Szafraniec, Marc and Krishnakumar, Kapil and Li, Yong and Ma, Xiaodong and Chandar, Sarath and Meier, Franziska and LeCun, Yann and Rabbat, Michael and Ballas, Nicolas},
      title={V-JEPA 2: Self-Supervised Video Models Enable Understanding, Prediction and Planning}, 
      journal = {arXiv preprint arXiv:2506.09985},
      year    = {2025}
}

@article{rubinstein1999cross,
  author  = {Rubinstein, Reuven},
  title   = {The Cross-Entropy Method for Combinatorial and Continuous Optimization},
  journal = {Methodology and Computing in Applied Probability},
  volume  = {1},
  number  = {2},
  pages   = {127--190},
  year    = {1999}
}

@article{deboer2005tutorial,
  author  = {De Boer, Pieter-Tjerk and Kroese, Dirk P. and Mannor, Shie and Rubinstein, Reuven Y.},
  title   = {A Tutorial on the Cross-Entropy Method},
  journal = {Annals of Operations Research},
  volume  = {134},
  number  = {1},
  pages   = {19--67},
  year    = {2005}
}

@inproceedings{okelly2020f1tenth,
  author    = {O'Kelly, Matthew and Zheng, Hongrui and Karthik, Dhruv and Mangharam, Rahul},
  title     = {{F1TENTH}: An Open-source Evaluation Environment for Continuous Control and Reinforcement Learning},
  booktitle = {Proceedings of the NeurIPS 2019 Competition and Demonstration Track},
  series    = {Proceedings of Machine Learning Research},
  volume    = {123},
  pages     = {77--89},
  year      = {2020},
  publisher = {PMLR}
}

@inproceedings{althoff2017commonroad,
  author    = {Althoff, Matthias and Koschi, Markus and Manzinger, Stefanie},
  title     = {{CommonRoad}: Composable Benchmarks for Motion Planning on Roads},
  booktitle = {IEEE Intelligent Vehicles Symposium (IV)},
  pages     = {719--726},
  year      = {2017}
}

@book{rajamani2011vehicle,
  author    = {Rajamani, Rajesh},
  title     = {Vehicle Dynamics and Control},
  edition   = {2},
  publisher = {Springer},
  year      = {2011}
}

@techreport{coulter1992implementation,
  author      = {Coulter, R. Craig},
  title       = {Implementation of the Pure Pursuit Path Tracking Algorithm},
  institution = {Carnegie Mellon University, Robotics Institute},
  number      = {CMU-RI-TR-92-01},
  year        = {1992}
}

@article{schulman2017proximal,
  author  = {Schulman, John and Wolski, Filip and Dhariwal, Prafulla and Radford, Alec and Klimov, Oleg},
  title   = {Proximal Policy Optimization Algorithms},
  journal = {arXiv preprint arXiv:1707.06347},
  year    = {2017}
}

@article{hochreiter1997long,
  author  = {Hochreiter, Sepp and Schmidhuber, J{\"u}rgen},
  title   = {Long Short-Term Memory},
  journal = {Neural Computation},
  volume  = {9},
  number  = {8},
  pages   = {1735--1780},
  year    = {1997}
}

@inproceedings{kostrikov2022offline,
  author    = {Kostrikov, Ilya and Nair, Ashvin and Levine, Sergey},
  title     = {Offline Reinforcement Learning with Implicit {Q}-Learning},
  booktitle = {International Conference on Learning Representations (ICLR)},
  year      = {2022}
}

@article{raffin2021stable,
  author  = {Raffin, Antonin and Hill, Ashley and Gleave, Adam and Kanervisto, Anssi and Ernestus, Maximilian and Dormann, Noah},
  title   = {Stable-{B}aselines3: Reliable Reinforcement Learning Implementations},
  journal = {Journal of Machine Learning Research},
  volume  = {22},
  number  = {268},
  pages   = {1--8},
  year    = {2021}
}

@article{brockman2016openai,
  author  = {Brockman, Greg and Cheung, Vicki and Pettersson, Ludwig and Schneider, Jonas and Schulman, John and Tang, Jie and Zaremba, Wojciech},
  title   = {{OpenAI} Gym},
  journal = {arXiv preprint arXiv:1606.01540},
  year    = {2016}
}

@inproceedings{kingma2015adam,
  author    = {Kingma, Diederik P. and Ba, Jimmy},
  title     = {Adam: A Method for Stochastic Optimization},
  booktitle = {International Conference on Learning Representations (ICLR)},
  year      = {2015}
}

@inproceedings{cho2014learning,
  author    = {Cho, Kyunghyun and van Merri{\"e}nboer, Bart and Gulcehre, Caglar and Bahdanau, Dzmitry and Bougares, Fethi and Schwenk, Holger and Bengio, Yoshua},
  title     = {Learning Phrase Representations using {RNN} Encoder--Decoder for Statistical Machine Translation},
  booktitle = {Proceedings of the Conference on Empirical Methods in Natural Language Processing (EMNLP)},
  year      = {2014}
}

@article{evans2024unifying,
  author  = {Benjamin David Evans and Raphael Trumpp and Marco Caccamo and Felix Jahncke and Johannes Betz and Hendrik Willem Jordaan and Herman Arnold Engelbrecht},
  title   = {Unifying {F1TENTH} Autonomous Racing: Survey, Methods and Benchmarks},
  journal = {arXiv preprint arXiv:2402.18558},
  year    = {2024}
}

@article{cadena2016past,
  author  = {Cadena, Cesar and Carlone, Luca and Carrillo, Henry and Latif, Yasir and Scaramuzza, Davide and Neira, Jos{\'e} and Reid, Ian and Leonard, John J.},
  title   = {Past, Present, and Future of Simultaneous Localization and Mapping: Toward the Robust-Perception Age},
  journal = {IEEE Transactions on Robotics},
  volume  = {32},
  number  = {6},
  pages   = {1309--1332},
  year    = {2016}
}

@article{heilmeier2020minimum,
  author  = {Heilmeier, Alexander and Wischnewski, Alexander and Hermansdorfer, Leonhard and Betz, Johannes and Lienkamp, Markus and Lohmann, Boris},
  title   = {Minimum Curvature Trajectory Planning and Control for an Autonomous Race Car},
  journal = {Vehicle System Dynamics},
  volume  = {58},
  number  = {10},
  pages   = {1497--1527},
  year    = {2020},
  doi     = {10.1080/00423114.2019.1631455}
}

@article{liniger2015optimization,
  author  = {Liniger, Alexander and Domahidi, Alexander and Morari, Manfred},
  title   = {Optimization-Based Autonomous Racing of 1:43 Scale {RC} Cars},
  journal = {Optimal Control Applications and Methods},
  volume  = {36},
  number  = {5},
  pages   = {628--647},
  year    = {2015}
}

@article{kabzan2019learning,
  author  = {Kabzan, Juraj and Hewing, Lukas and Liniger, Alexander and Zeilinger, Melanie N.},
  title   = {Learning-Based Model Predictive Control for Autonomous Racing},
  journal = {IEEE Robotics and Automation Letters},
  volume  = {4},
  number  = {4},
  pages   = {3363--3370},
  year    = {2019}
}

@inproceedings{becker2023model,
  author    = {Becker, Jonathan and Imholz, Nadine and Schwarzenbach, Luca and Ghignone, Edoardo and Baumann, Nicolas and Magno, Michele},
  title     = {Model- and Acceleration-based Pursuit Controller for High-Performance Autonomous Racing},
  booktitle = {IEEE International Conference on Robotics and Automation (ICRA)},
  year      = {2023}
}

@inproceedings{pomerleau1988alvinn,
  author    = {Pomerleau, Dean A.},
  title     = {{ALVINN}: An Autonomous Land Vehicle in a Neural Network},
  booktitle = {Advances in Neural Information Processing Systems (NeurIPS)},
  volume    = {1},
  year      = {1988}
}

@article{bojarski2016end,
  author  = {Bojarski, Mariusz and Del Testa, Davide and Dworakowski, Daniel and Firner, Bernhard and Flepp, Beat and Goyal, Prasoon and Jackel, Lawrence D. and Monfort, Mathew and Muller, Urs and Zhang, Jiakai and Zhang, Xin and Zhao, Jake and Zieba, Karol},
  title   = {End to End Learning for Self-Driving Cars},
  journal = {arXiv preprint arXiv:1604.07316},
  year    = {2016}
}

@inproceedings{ross2011reduction,
  author    = {Ross, St{\'e}phane and Gordon, Geoffrey and Bagnell, Drew},
  title     = {A Reduction of Imitation Learning and Structured Prediction to No-Regret Online Learning},
  booktitle = {International Conference on Artificial Intelligence and Statistics (AISTATS)},
  series    = {Proceedings of Machine Learning Research},
  volume    = {15},
  pages     = {627--635},
  year      = {2011}
}

@article{mnih2015human,
  author  = {Mnih, Volodymyr and others},
  title   = {Human-Level Control through Deep Reinforcement Learning},
  journal = {Nature},
  volume  = {518},
  number  = {7540},
  pages   = {529--533},
  year    = {2015}
}

@inproceedings{fujimoto2018addressing,
  author    = {Fujimoto, Scott and van Hoof, Herke and Meger, David},
  title     = {Addressing Function Approximation Error in Actor-Critic Methods},
  booktitle = {International Conference on Machine Learning (ICML)},
  year      = {2018}
}

@article{wurman2022outracing,
  author  = {Wurman, Peter R. and others},
  title   = {Outracing Champion {Gran Turismo} Drivers with Deep Reinforcement Learning},
  journal = {Nature},
  volume  = {602},
  pages   = {223--228},
  year    = {2022}
}

@inproceedings{hell2024lidar,
  author    = {Hell, M{\'a}t{\'e} and Hajgat{\'o}, Gergely and Bog{\'a}r-N{\'e}meth, {\'A}rmin and B{\'a}ri, Gergely},
  title     = {A {LiDAR}-based Approach to Autonomous Racing with Model-Free Reinforcement Learning},
  booktitle = {IEEE Intelligent Vehicles Symposium (IV)},
  pages     = {258--263},
  year      = {2024}
}

@article{czechmanowski2025learning,
  author  = {Czechmanowski, Grzegorz and W{\k{e}}grzynowski, Jan and Kicki, Piotr and Walas, Krzysztof},
  title   = {On Learning Racing Policies with Reinforcement Learning},
  journal = {arXiv preprint arXiv:2504.02420},
  year    = {2025}
}

@article{zarrar2024tinylidarnet,
  author  = {Zarrar, Mohammed Misbah and Weng, Qitao and Yerjan, Bakhbyergyen and Soyyigit, Ahmet and Yun, Heechul},
  title   = {{TinyLidarNet}: 2{D} {LiDAR}-based End-to-End Deep Learning Model for {F1TENTH} Autonomous Racing},
  journal = {arXiv preprint arXiv:2410.07447},
  year    = {2024}
}

@article{koirala2024f1tenth,
  author  = {Koirala, Prajwal and Fleming, Cody},
  title   = {{F1TENTH} Autonomous Racing With Offline Reinforcement Learning Methods},
  journal = {arXiv preprint arXiv:2408.04198},
  year    = {2024}
}

@inproceedings{brunnbauer2022latent,
  author    = {Brunnbauer, Axel and Berducci, Luigi and Brandst{\"a}tter, Andreas and Lechner, Mathias and Hasani, Ramin and Rus, Daniela and Grosu, Radu},
  title     = {Latent Imagination Facilitates Zero-Shot Transfer in Autonomous Racing},
  booktitle = {IEEE International Conference on Robotics and Automation (ICRA)},
  year      = {2022}
}

@article{shrestha2023sense,
  author  = {Shrestha, Elena and Reddy, Chetan and Wan, Hanxi and Zhuang, Yulun and Vasudevan, Ram},
  title   = {Sense, Imagine, Act: Multimodal Perception Improves Model-Based Reinforcement Learning for Head-to-Head Autonomous Racing},
  journal = {arXiv preprint arXiv:2305.04750},
  year    = {2023}
}

@article{lidardreamer2025,
  author  = {Kim, Myeongjun and Park, Jong-Chan and Choi, Sang-Min and Kim, Gun-Woo},
  title   = {{LiDAR Dreamer}: Efficient World Model for Autonomous Racing with Cartesian-Polar Encoding and Lightweight State-Space Cells},
  journal = {Information},
  volume  = {16},
  number  = {10},
  pages   = {898},
  year    = {2025},
  doi     = {10.3390/info16100898}
}

@inproceedings{wu2022daydreamer,
  author    = {Wu, Philipp and Escontrela, Alejandro and Hafner, Danijar and Goldberg, Ken and Abbeel, Pieter},
  title     = {{DayDreamer}: World Models for Physical Robot Learning},
  booktitle = {Conference on Robot Learning (CoRL)},
  series    = {PMLR},
  volume    = {205},
  pages     = {2226--2240},
  year      = {2022}
}

@inproceedings{hansen2024tdmpc2,
  author    = {Hansen, Nicklas and Su, Hao and Wang, Xiaolong},
  title     = {{TD-MPC2}: Scalable, Robust World Models for Continuous Control},
  booktitle = {International Conference on Learning Representations (ICLR)},
  year      = {2024}
}

@article{maes2026lewm,
  author  = {Maes, Lucas and Le Lidec, Quentin and Scieur, Damien and LeCun, Yann and Balestriero, Randall},
  title   = {{LeWorldModel}: Stable End-to-End Joint-Embedding Predictive Architecture from Pixels},
  journal = {arXiv preprint arXiv:2603.19312},
  year    = {2026}
}

@article{sobal2025plds,
  author  = {Vlad Sobal and Wancong Zhang and Kyunghyun Cho and Randall Balestriero and Tim G. J. Rudner and Yann LeCun},
  title   = {Learning from Reward-Free Offline Data: A Case for Planning with Latent Dynamics Models},
  journal = {arXiv preprint arXiv:2502.14819},
  year    = {2025}
}

@inproceedings{williams2017mppi,
  author    = {Williams, Grady and Wagener, Nolan and Goldfain, Brian and Rehg, James M. and Boots, Byron and Theodorou, Evangelos A.},
  title     = {Information Theoretic {MPC} for Model-Based Reinforcement Learning},
  booktitle = {IEEE International Conference on Robotics and Automation (ICRA)},
  pages     = {1714--1721},
  year      = {2017}
}

\end{document}